\def\PaperTitle{Attributing Steering Outcomes: How Concept Selection Changes Method Comparisons}
\documentclass{article}
\usepackage[sglblindworkshop,final]{neurips_2026}
\workshoptitle{ATTRIB: Attributing Model Behavior at Scale}
\usepackage[utf8]{inputenc}
\usepackage{iftex}
\ifXeTeX
  \usepackage{fontspec}
  \newfontfamily\multilingualfont{Arial Unicode MS}

\else
  \usepackage[T2A,T1]{fontenc}
  
  \usepackage{CJKutf8}
\fi
\usepackage{booktabs}
\usepackage{amsmath}
\usepackage[expansion=false]{microtype}
\usepackage{tabularx}
\usepackage{hyperref}
\hypersetup{
  colorlinks=false,
  pdfborder={0 0 1},
  linkbordercolor={0 1 1},
  citebordercolor={0 1 1},
  urlbordercolor={0 1 1}
}
\usepackage{url}
\usepackage{xcolor}
\usepackage{graphicx}
\usepackage{placeins}
\usepackage{tikz}
\usetikzlibrary{arrows.meta, positioning, fit, backgrounds, calc}
\usepackage{enumitem}
\setlist[itemize]{itemsep=1pt, topsep=3pt, parsep=0pt}
\renewcommand{\arraystretch}{0.93}

\providecommand{\PaperTitle}{Testing Natural Language Autoencoder Explanations through Steering}
\title{\PaperTitle}
\author{Gomathy Venkata Krishnan \\
University of Southern California
\And Daniel Tabach \\
Georgia Institute of Technology
\And Aaron Ren \\
University of Maryland, College Park}

\begin{document}
\maketitle
\begin{abstract}
Interpretability methods often select the behaviors used to evaluate them, so
measured success may depend on both the method and the selected concepts.
Natural Language Autoencoders (NLAs) describe model activations in text and
reconstruct edited descriptions to steer output. We test NLA steering on
Qwen2.5-7B and Gemma-3-12B. On concept sets selected using NLA results, NLA
places concept words in 44.2\% of Qwen responses and 38.8\% of Gemma responses,
more than the other activation methods. On Qwen, NLA's lead over DiffMean is
26.8 points on the 14 concepts that passed NLA's full selection process, but
12.4 points on a random set of 50 concepts with matched word lists and tuning;
NLA's incidence changes from 44.2\% to 25.1\%. In a matched Qwen search, NLA
leads on both methods' 20-concept sets, with no evidence that either method
benefits from its own selected set. On 10 concepts chosen before steering,
DiffMean has the higher mean under both measures, while corrected judge
comparisons leave room for either ordering. The small panel also changes word
lists and tuning, so these results do not identify concept selection as the
sole cause. Concept selection shapes the comparison, and evaluation should
report how concepts, word lists, and steering strengths were chosen. Direct
prompting outscores every activation method we test.
\end{abstract}

\section{Introduction}

Natural Language Autoencoders (NLAs) verbalize a captured activation and
reconstruct an edited explanation back into activation space
\citep{frasertaliente2026nla}.\footnote{Accepted to the Third NeurIPS Workshop
on Attributing Model Behavior at Scale: Data Attribution and Provenance
(\mbox{ATTRIB 2026}). Code and experiment artifacts are available at
\url{https://github.com/gmath-cdr/nla_steering/tree/main}.} This
creates a direct way to test an explanation: build a direction from the
difference between reconstructions and measure how the model's output changes.
We study when this procedure produces useful steering directions and
how consistently it performs across evaluation settings. Because
interpretability methods can help identify the concepts subsequently evaluated,
we test NLA steering on both method-developed and independently assembled
concept sets. We compare NLA steering with
contrastive activation addition
(CAA, \citealp{panickssery2023caa}), difference in means
(DiffMean, \citealp{marks2023geometry}), sparse autoencoder steering
(SAE, \citealp{templeton2024scaling}), low-rank representation fine-tuning
(LoReFT, \citealp{wu2024reft}), prompting, and matched random controls on
Qwen2.5-7B and Gemma-3-12B. Section~\ref{sec:method-panel} describes the initial
concept sets; Section~\ref{sec:generalization} reports the random and matched-search evaluations. Our contributions are as follows.
\begin{itemize}[leftmargin=1.2em,itemsep=1pt,topsep=2pt,parsep=0pt]
\item NLA steering places concept words in more responses than the evaluated
activation baselines on both models' selected concept sets. Tests across steering
strengths against CAA and DiffMean support this advantage at most comparable
rates of passing the quality checks.
\item NLA also leads on a matched random set of 50 concepts and on both sets
in a matched Qwen search, showing that its gains extend beyond one evaluation
panel.
\item We examine injection timing, direction geometry, explanation source, and
concept-set construction to identify conditions under which NLA steering is effective.
\end{itemize}

\section{Related work}

Fixed-direction steering builds one direction and reuses it everywhere.
Activation addition \citep{turner2023activation} and CAA derive theirs from
paired activation contrasts, sparse autoencoder decoder directions double as
steering vectors with Gemma Scope \citep{lieberum2024gemmascope} supplying
ours, and LoReFT trains a low-rank intervention on frozen hidden states.
AxBench benchmarks these in one harness \citep{wu2025axbench}. We extend that
comparison to NLA steering \citep{frasertaliente2026nla}, which rebuilds a
direction for each prompt.
Several other methods translate activations into language.
SelfIE \citep{chen2024selfie} patches token embeddings to elicit
self-explanations, Patchscopes \citep{ghandeharioun2024patchscopes} projects
hidden states through the model's own vocabulary head, and LatentQA
\citep{pan2024latentqa} trains a decoder to answer natural-language questions
about a representation. \citet{karvonen2025activationoracles} train general-purpose
activation oracles to answer questions about model activations.
\citet{chalnev2026cycleconsistency} test whether cycle consistency improves
these explanations.
\citet{sun2025hypersteer} train hypernetworks to build steering vectors from a
natural-language steering prompt and, in their strongest variant, the target
model's internal state. This makes prompt conditioning a direct point of
comparison for our test of explanation sources.
\citet{jacovi2020faithfully} distinguish \emph{plausible}
explanations, which look reasonable to a human, from \emph{faithful} ones,
which reflect the model's actual process. Our intervention tests (editing the
verbalization and measuring behavioral change) assess the utility of the
verbalizer and reconstructor together. Steering success alone does not establish
that the original explanation faithfully describes the captured activation.
Our study focuses on how the test concepts are chosen.
\citet{kriegeskorte2009circular} show that using the same data
to select measurements and test them can bias the result. We use separate
prompts for selection and final evaluation.
This raises a related question: should methods be compared only on concepts found
through one method? Studies based on
AxBench use its fixed list, so every method is measured on the same concepts.
A method that searches for concepts it can steer may instead be evaluated on
the concepts returned by its own search. We study how this choice affects the
comparison.

\section{Method}
\label{sec:method}

\begin{figure}[!h]
\centering
\includegraphics[width=\linewidth]{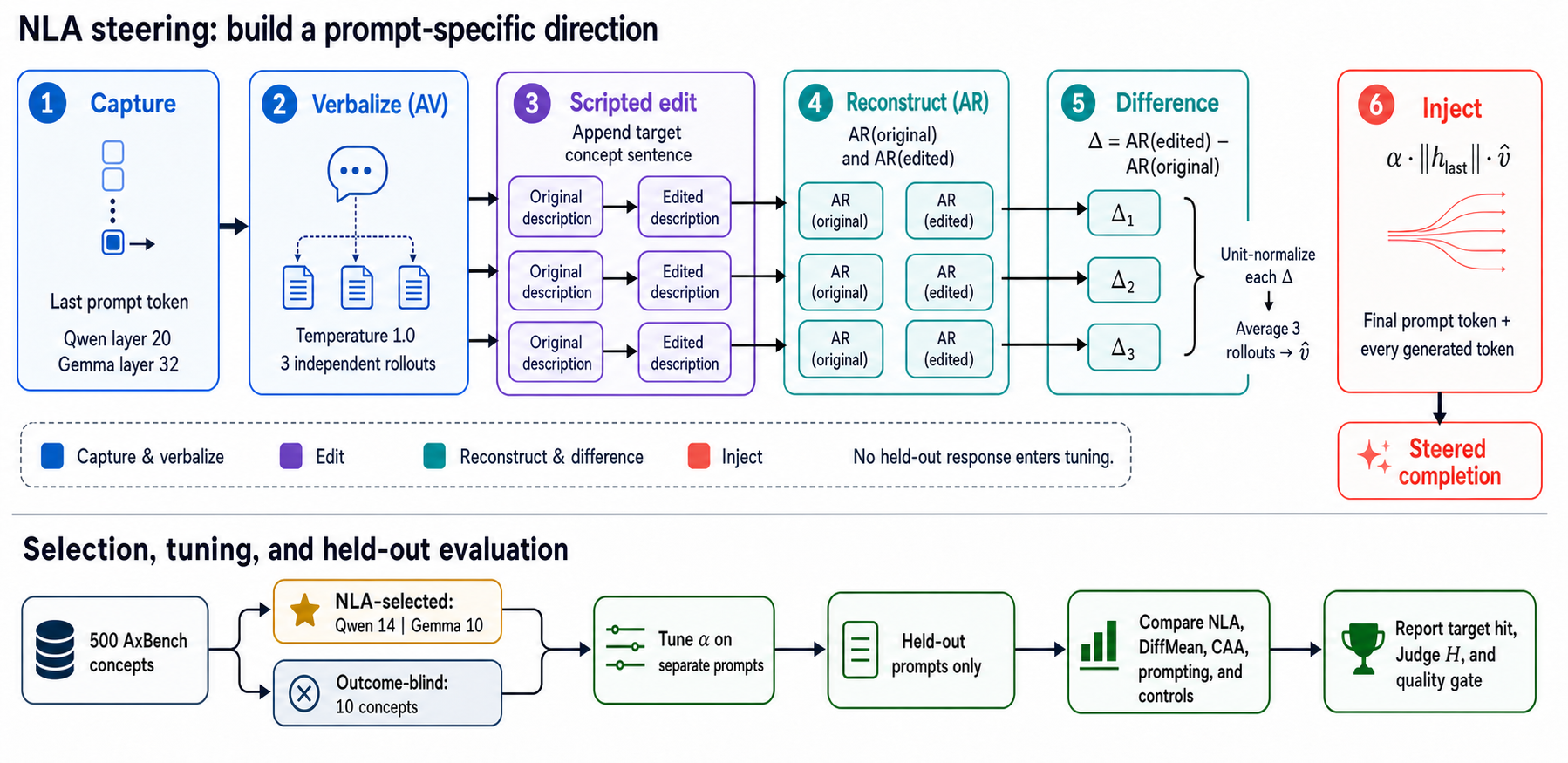}
\caption{How a steering direction is built (top) and how the concepts,
coefficient, and held-out evaluation were set up (bottom).}
\label{fig:pipeline}
\end{figure}

\textbf{How NLA steering builds a direction.}\label{sec:method-avedit}
A natural language autoencoder (NLA) uses two fine-tuned models with a frozen
base model \citep{frasertaliente2026nla}. An activation verbalizer (AV) maps a
residual-stream vector to a natural-language description. An activation
reconstructor (AR) maps that text back to a vector. We reuse the released
checkpoints for Qwen2.5-7B-Instruct
\citep{qwen2024qwen25} (layer 20) and Gemma-3-12B-it
\citep{gemmateam2025gemma3} (layer 32) unchanged throughout, and call the
method built from them NLA steering. Figure~\ref{fig:pipeline} shows the six
steps. We capture the residual stream at the last prompt token and verbalize
it. We then append a sentence that names the target concept and reconstruct
both descriptions. Their difference gives the direction. We add $\alpha
\cdot \lVert h_{\text{last}}\rVert \cdot \hat v$ at the capture layer, first
at the final prompt token and then at every generated token.
Appendix~\ref{sec:method-details} gives the implementation details.

\textbf{Baseline steering methods.}\label{sec:method-baselines}
We build DiffMean and CAA from the same 72 positive and 72 negative examples
per concept that AxBench uses \citep{wu2025axbench}. We scale each direction
to the same length as the NLA direction and add it at the same layer. This
prevents a method from benefiting from a larger perturbation. DiffMean is the mean activation
over the positive examples minus the mean over the negative ones, untrained
\citep{marks2023geometry}. CAA takes its direction from same-prompt contrastive
pairs \citep{panickssery2023caa}, with either one global coefficient (fixed
CAA) or one tuned per concept (calibrated CAA). The fixed-direction baselines
apply across the prompt and during decoding, NLA steering at the final prompt
token and during decoding.

\textbf{Choosing the concepts to test on.}\label{sec:method-panel}
A steering method must be evaluated on a chosen set of concepts. Our initial
evaluation uses three sets. For the first two, NLA steering selects concepts in three passes over the
500 concepts in AxBench Concept500. The passes are an initial test on all 500
concepts, a strength sweep for the survivors, and a new test on fresh prompts.
We keep a concept when steering changes the output, the change holds under
resampling, the effect appears across several prompts, and the responses stay
readable and relevant. This gives 14 concepts on Qwen and 10 on Gemma. For the
third set we choose 10 concepts from their labels and prompts alone, using no
steering result.

\textbf{What we measure.}\label{sec:method-metrics}
For the initial evaluations, we count concept words and use an LLM judge to
score the saved responses. The random-50 evaluation reports concept-word scores and automated
quality checks, without new judge scores. Each
concept comes with a short list of words that express it. The first measure is the percentage of
responses containing one of these words, as a whole word or phrase, ignoring
case. The first two sets use the list fixed when the concept was chosen. The
third uses words from the concept label, fixed before we saw any output, so it
is a separate check rather than a matched comparison.
The second scores concept relevance, instruction relevance, and fluency with
an LLM judge, \texttt{gpt-4o-mini-2024-07-18} at temperature 0, following
AxBench
\citep{wu2025axbench}. Each ranges from 0 to 2, and we report their harmonic
mean $H$, a combined score that is low when any component is low and zero
when any component is zero.
{In a separate robustness check, GPT-5.6 reproduces the primary
\texttt{gpt-4o-mini} judge's central selected-panel ordering: NLA ranks above
DiffMean and both CAA variants on both models. Human labels agree with
GPT-5.6's binary usable labels on 84.8\% of the checked records
(Appendix~\ref{sec:human-rubric}). This is an indirect check because the human
comparison concerns binary usability rather than the numerical AxBench scores.}
A direction can increase the concept-word percentage while making the text worse, so we
report it over all generated responses and flag, separately, any response
shorter than 8 or longer than 350 words, repeating more than 10\% of its
three-word sequences, or sharing less than 12\% of its vocabulary with the
matched unsteered response, which can flag answers that wander off the
question. We also compare methods at similar rates of passing these quality checks. Failing responses stay in the denominator of the main
percentage. We tune steering strength per concept on separate prompts, maximising concept
words on the first two sets and $H$ on the third. No held-out response enters
this tuning. Per-concept discovery and confirmation gates use the 5th
percentile of 2,000 paired completion-level bootstrap resamples as a one-sided
95\% lower bound. Panel-level intervals instead resample concepts; the
preselected panel's planned comparisons use a multilevel concept-and-prompt
bootstrap with Holm correction. The appendix gives the study-specific procedures.

\section{Experimental results}
\label{sec:results}

\subsection{Concepts NLA steering selected itself}
\begin{figure}[t]
\centering
\includegraphics[width=\linewidth]{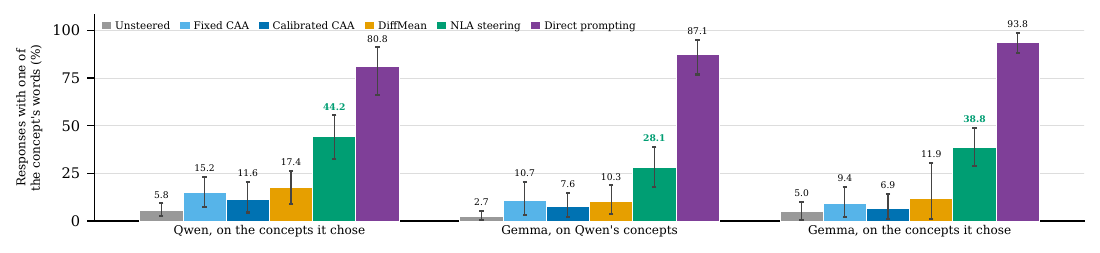}
\caption{Every method on the three held-out evaluations, with 95\%
concept-bootstrap intervals. Read left to right: Qwen on the concepts its own
search returned, those same concepts moved to Gemma, then Gemma on the
concepts its own search returned. The abstract's 44.2\% and 38.8\% are the
first and third groups. On the Qwen-selected concepts, NLA's concept-word percentage is 16.1 percentage points
lower on Gemma than on Qwen; this cross-model comparison does not isolate
concept selection. Direct prompting increases on Gemma.}
\label{fig:selection-matrix}
\end{figure}

\textbf{The Qwen-selected concepts: 14 concepts.}
Of 30 concepts carried into the final round, 14 met every requirement,
landing a concept word in 53.6\% of responses against 6.7\% unsteered and
7.6\% for a random direction. Those 30 had already passed the first round,
so 14 of 30 is a rate among candidates, not among the original 500.
These are confirmation-round results. In the separate matched-baseline
evaluation in Figure~\ref{fig:selection-matrix}, NLA reaches 44.2\%.
Every direction has the same length and is added at the same layer on the same
prompts, so differences do not come from a larger perturbation. We test whether
rebuilding a direction per prompt beats reusing one fixed direction.
NLA steering gives the highest activation-method score on each of these sets
(Figure~\ref{fig:selection-matrix}). Tests across steering strengths compare methods at similar rates of passing
the automated quality checks. NLA exceeds CAA and DiffMean across most of
these comparisons
(Appendix~\ref{sec:quality-matched}).
Prompting gives higher scores than every activation method in all three groups.
We also measure factual accuracy because the quality checks do not assess
whether an answer is correct. On a 0--2 scale, NLA steering scores 0.54 below
unsteered generation, against 0.04 for a random direction of the same size, so
the matched control does not account for the full difference. For the automated quality checks,
81.2\% of Qwen responses from NLA
steering pass the quality checks, compared with 95--98\% for the baselines.

\textbf{The Gemma-selected concepts: 10 concepts.}\label{sec:gemma-independent}
Running the same three passes on Gemma also ranks NLA steering
first among the activation methods, at 38.8\% against 11.9\% for DiffMean,
with prompting at 93.8\%. The two sets hold different concepts, so we compare
ranks within each rather than numbers across them. Because NLA steering selected both sets, we also
evaluate a third set chosen without steering results.
Table~\ref{tab:gemma-independent} reports the within-model baseline results.
Appendix~\ref{sec:panel14-council} gives judge scores on the Qwen-selected
concepts evaluated on both models.

\textbf{What the directions look like.}\label{sec:positional}\label{sec:what-discovered}
Three analyses describe the directions themselves. First, adding the direction
at the user's prompt tokens has little measurable effect. The effect appears
at the final prompt token and during generation. Second, the directions are
reproducible but are not specific to one concept. Directions built from different prompts have cosine similarities of
0.716--0.807 to their concept averages. The closest pair built for two \emph{different} concepts is
closer still, at 0.866. The model's text reflects this overlap. Asked about Cuzco and
Machu Picchu, with no military language in the prompt, steering toward concept
11, political and legal language, produces ``\ldots a significant political and
military center.'' \emph{Military} belongs to concept 186, whose direction is
close to concept 11's.
Third, the directions point toward the
concept's own words, the same words we score against, more than a random
direction does (+36.9 points on Qwen, +33.5 on Gemma). The directions carry the
concept's vocabulary, but that does not explain how the steering changes the
output.
Appendix~\ref{sec:diagnostics} gives the direction and injection-position checks.

\subsection{The concepts chosen in advance}
\label{sec:outcome-blind-panel}
Appendix~\ref{sec:outcome-blind-panel-appendix} gives the evaluation setup
(Table~\ref{tab:axb44-protocol}) and planned comparisons.
For the third set, we selected five lexical or domain concepts and five
abstract or stylistic concepts using only AxBench labels and prompts. We froze
the panel before running any steering and excluded historical steering scores
from selection. For each method we tune one coefficient per concept on one group
of prompts and report results on two separate groups. Scores are lower for all
methods here, so we focus on the ordering. The judge score is our main measure,
and counting concept words checks that the judge alone does not determine
it.

\begin{figure}[t]
\centering
\includegraphics[width=\linewidth]{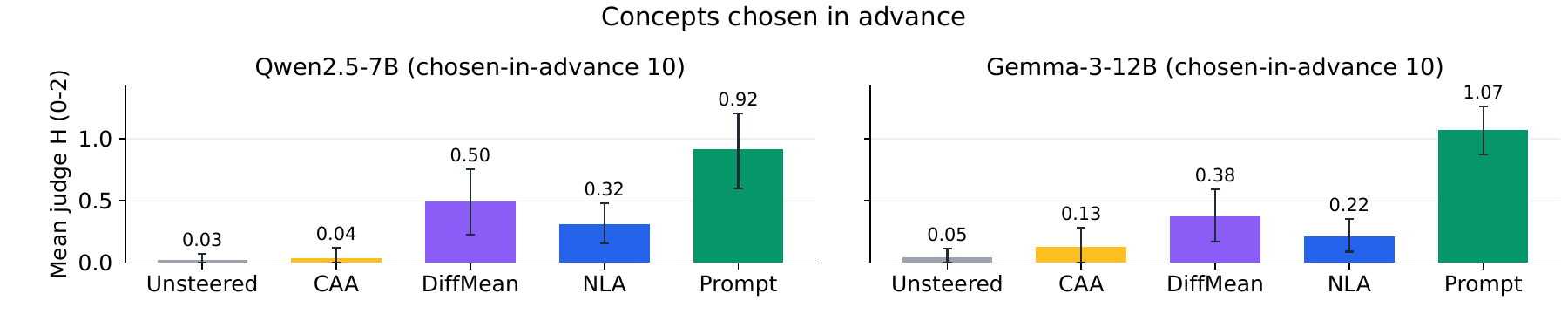}
\caption{Concepts chosen in advance. Mean held-out AxBench judge scores on the
same 10 concepts. Error bars are 95\% concept-bootstrap intervals from 20,000
resamples ($n=80$ per model and method).}
\label{fig:headline-results}
\end{figure}

Both measures place DiffMean first among the activation methods (Figure~\ref{fig:headline-results}). Its
judge score is $H=0.497$ compared with 0.315 for NLA steering on Qwen, and
0.377 compared with 0.220 on Gemma. DiffMean also produces more concept words:
26.3\% versus 22.5\% on Qwen, and 32.5\% versus 13.8\% on Gemma. Both measures
rank the activation methods in the same order: DiffMean, NLA steering, and
calibrated CAA. Prompting has the highest score overall ($H=0.916$ on Qwen and
1.075 on Gemma). This ordering differs from the first two concept sets under
both measures. Concept choice may contribute to the change,
although the word lists and tuning objectives also differ. We planned the judge
comparisons before the experiment. After correcting for multiple comparisons
\citep{holm1979simple}, the results leave room for either ordering
(Table~\ref{tab:axb44-primary}). The
concept-word measure gives clearer separation between NLA steering and
calibrated CAA on Qwen ($p=.0012$) than on Gemma ($p=.0756$).
{Appendix~\ref{sec:v2} tests a larger random set of 50 concepts
with matched word lists and tuning. That study measures concept-word percentage
but has no new judge scores, so it does not test whether the judge ordering
also changes.}

\subsection{Generalization across concept sets}
\label{sec:generalization}
Using the same word lists and tuning procedure as the selected-panel tests, NLA exceeds
DiffMean on 50 randomly sampled concepts by 12.4 percentage points on Qwen
(95\% CI $[6.1,18.9]$) and 8.8 points on Gemma ($[2.1,15.0]$).
This shows that NLA can increase concept-word use beyond the NLA-selected sets; it does not
establish the same ordering for judge scores. The random pool excludes
earlier reported concepts, but not all previously screened concepts
(Appendix~\ref{sec:random50-panel}).

In the matched Qwen search, each method selects 20 concepts from the same
100-concept pool, with eight concepts shared. NLA leads DiffMean by 12.5 points
on the NLA-selected set and 24.1 points on the DiffMean-selected set.
The difference between these leads is uncertain (95\% CI $[-28.4,+5.3]$),
so the study does not clearly show whether either method benefits from
choosing its own concepts. These sets did not undergo
the original 14-concept confirmation procedure
(Appendix~\ref{sec:matched-tuning-comparison}).
Appendix~\ref{sec:diffmean-mirror} reports separate attempts to apply the
original selection procedure to DiffMean, including the limits of those comparisons.
The test of explanation sources further shows that using the current prompt's
description produces concept words more often than using another prompt's
description or one fixed description. Fewer responses pass the automated quality checks
(Appendix~\ref{sec:explanation-source-ablation}).

\section{Limitations}
\label{sec:limitations}
{
The set chosen before steering has 10 concepts and uses different word lists
and tuning, so it does not isolate concept choice. The random test uses 50
concepts with matched settings, but it is one fixed sample and has only the
word measure. It excludes earlier reported concepts rather than all screened
concepts. The matched Qwen test uses 20 concepts per method, but its wide
interval may hide smaller differences. We study two models and one NLA
implementation. The fixed-direction methods use different token positions.

{Two authors scored 112 rubric records in total, 56 each, to assess agreement
with Opus~5 and GPT-5.6. Agreement on the usable label is 85.7\% with Opus~5
($\kappa=0.71$) and 84.8\% with GPT-5.6 ($\kappa=0.69$). GPT-5.6 also
reproduces the primary \texttt{gpt-4o-mini} judge's central selected-panel
ordering: NLA ranks above DiffMean and both CAA variants on both models. The
human check therefore provides indirect support for that ordering, although
it assesses binary usability rather than the numerical AxBench scores.}

The main edit appends the target concept. It directly tests whether the
reconstructor turns that edit into a behavioral change. Whether the original
explanation fully describes the activation remains a separate question. The
explanation-source test compares the current prompt, another prompt, and one
fixed prompt. It does not include an explanation written by a researcher. The Qwen sparse
autoencoder operates one layer away from the target layer.
}

\textbf{Societal impact and mitigations.} NLA editing may support model audits
by testing whether activation descriptions are linked to behavior, but it can
also direct outputs toward unwanted topics. We do not release new fine-tuned
checkpoints. We report measured quality and factuality changes and ask users to
follow the model providers' terms of use.

\section{Conclusion}

Concept selection changes the measured comparison. On Qwen, NLA's lead over
DiffMean is 26.8 points on the 14 concepts that passed NLA's full selection
process and 12.4 points on the matched random set. NLA also leads on both
20-concept sets in the matched search, with no evidence that either method
benefits from its own selected set. On the 10 concepts chosen before steering,
DiffMean has the higher mean under both measures, but the corrected judge
comparisons leave room for either ordering. That panel also changes word lists
and tuning, and post-hoc matched-measure retuning leaves wide intervals on both
models. Concept selection therefore shapes which behaviors enter the
comparison but does not alone explain the ranking.

Direct prompting outscores every activation method. Steering remains useful
when the prompt must remain fixed or is itself the object of study.
Attribution benchmarks should report how concepts, word lists, steering
strengths, and token positions were chosen, and should test more than one
concept set.

\clearpage

\bibliographystyle{plainnat}
\bibliography{nla_av_edit_results}

\clearpage
\appendix
\section*{Appendix}

\section{Method implementation details}
\label{sec:method-details}

\begin{table*}[!ht]
\centering
\scriptsize
\renewcommand{\arraystretch}{0.86}
\caption{Full held-out columns for the
Qwen-selected concepts ($n=224$/row). Target word is the percentage of
responses containing one of the concept's words, coverage is prompt coverage,
and quality is the automated pass rate. Strongest random reports, per concept,
whichever of three random seeds scored highest. On Gemma those completions
almost all fail the checks on repeated trigrams, so that row's lift is not
compared at equal output quality. N/A marks comparisons with no applicable reference.}
\label{tab:panel-full}
\begin{tabular}{llrrrrr}
\toprule
Model & Method & Target word & Coverage & Quality & Lift/base & Lift/random \\
\midrule
Qwen2.5-7B & Unsteered & 5.8 & 8.0 & 98.2 & 0.0 & N/A \\
Qwen2.5-7B & Strongest random & 8.0 & 10.7 & 96.4 & 2.2 & N/A \\
Qwen2.5-7B & Fixed CAA & 15.2 & 21.4 & 96.0 & 9.4 & 7.1 \\
Qwen2.5-7B & Calibrated CAA & 11.6 & 17.9 & 96.4 & 5.8 & 3.6 \\
Qwen2.5-7B & DiffMean & 17.4 & 24.1 & 95.1 & 11.6 & 9.4 \\
Qwen2.5-7B & NLA steering & 44.2 & 58.0 & 81.2 & 38.8 & 33.9 \\
Qwen2.5-7B & Direct prompting & 80.8 & 84.8 & 79.0 & 75.0 & 72.8 \\
\midrule
Gemma 3 12B & Unsteered & 2.7 & 4.5 & 98.2 & 0.0 & N/A \\
Gemma 3 12B & Strongest random & 0.9 & 1.8 & 0.0 & -1.8 & N/A \\
Gemma 3 12B & Fixed CAA & 10.7 & 17.0 & 24.1 & 8.0 & 9.8 \\
Gemma 3 12B & Calibrated CAA & 7.6 & 10.7 & 85.7 & 4.9 & 6.7 \\
Gemma 3 12B & DiffMean & 10.3 & 13.4 & 60.7 & 7.6 & 9.4 \\
Gemma 3 12B & NLA steering & 28.1 & 36.6 & 79.5 & 27.2 & 25.4 \\
Gemma 3 12B & Direct prompting & 87.1 & 92.9 & 84.8 & 84.4 & 86.2 \\
\bottomrule
\end{tabular}
\end{table*}

The main text (Section~\ref{sec:method-avedit}) summarizes the six-step
NLA steering procedure. This section gives the details of each step.

\textbf{Capture.} For a given target prompt, we run the target model once and
read the residual stream after one fixed decoder layer. We use layer 20 of 28
for Qwen2.5-7B-Instruct and layer 32 of 48 for Gemma-3-12B-it. We read the
activation at the last token of the user prompt, before the model generates a
response. This gives one $d_{\text{model}}$-dimensional vector per prompt.

\textbf{Verbalize.} The activation verbalizer (AV) is a separate fine-tuned
checkpoint of the same base model. It is not shown the vector as text or
numbers. A fixed carrier prompt contains one designated marker token. We
replace that token's input embedding with the captured vector, after rescaling
it to a fixed norm. We then pass the sequence to the model as
\texttt{inputs\_embeds}. The AV generates from this modified
prompt at temperature 1.0, producing a natural-language description wrapped
in \texttt{<explanation>} tags. We draw three independent AV rollouts per
captured activation and treat them identically through the steps below,
averaging out sampling noise before it enters the steering direction.

\textbf{Edit.} We apply a fixed, deterministic, scripted transform to each AV
rollout's raw description. For the initial tests, later tests, and panel-14
runs, this appends the sentence ``The representation specifically concerns:
\{concept\}.'' before the closing tag, where \{concept\} is the ground-truth
AxBench concept label. A large language model (LLM) or a human does not produce
this edit. A program checks that the edit changes the string, so the resulting
steering direction is not zero.

\textbf{Reconstruct and difference.} The activation reconstructor (AR) is a
third checkpoint: the first 21 (or 33, for Gemma) layers of the base model
with the final layer norm and language-modeling head removed and replaced by
a linear value head. Given a text string, it runs the truncated backbone,
reads the final-token hidden state, and projects it through the value head to
predict a $d_{\text{model}}$-dimensional activation vector. It is a learned
approximate reconstructor, not an exact inverse of verbalization. For each AV rollout we compute
$\Delta = \mathrm{AR}(\text{edited}) - \mathrm{AR}(\text{original})$, unit-normalize
$\Delta$, average the three rollouts' unit deltas, and renormalize that average
to obtain a single unit steering direction per prompt. This normalization
removes the magnitude. The scalar coefficient $\alpha$ sets the strength when
the direction is added. The same construction supports both a fixed $\alpha$
and a value tuned for each concept
(Section~\ref{sec:method-panel}).

\textbf{Inject.} During generation, a forward hook on the same decoder layer
used for capture adds $\alpha \cdot \lVert h_{\text{last}}\rVert \cdot
\hat{v}$ to the residual stream at the last token position, where $\hat v$ is
the unit direction above and $\lVert h_{\text{last}}\rVert$ is that token's
own current residual norm. We use this rule for NLA steering, CAA, and
DiffMean, so all methods use the same scaling. The hook runs once when the
prompt is processed and again at every generated token. The direction is
therefore added throughout the completion.

\textbf{Bootstrap lower bound.} The per-concept discovery and confirmation
gates resample paired responses 2,000 times under a fixed seed, recording
whether each response contains a concept word. We calculate the difference
in concept-word percentage for each resample and use its 5th percentile as a
one-sided 95\% lower bound. These bounds determine whether we retain an
individual concept. They differ from the intervals reported for a full panel.
The selected-panel figures resample concepts. The comparisons on concepts
chosen before steering use the multilevel concept-and-prompt bootstrap described in
Appendix~\ref{sec:outcome-blind-panel-appendix}.

\section{Comparisons at similar output quality}
\label{sec:quality-matched}
This section expands the comparison at equal output quality from
Section~\ref{sec:results}. We use the full CAA and DiffMean coefficient
sweeps collected on the calibration split (14 concepts, $n=112$ per point,
$\alpha \in \{0.1,\ldots,0.75\}$ Qwen, $\{0.1,\ldots,0.5\}$ Gemma) to
interpolate each baseline to NLA's own quality level (Table~\ref{tab:quality-matched-summary}).

\begin{table}[ht]
\centering\small
\caption{Comparison at equal output quality. ``Raw'' is each method's reported
setting from Table~\ref{tab:panel-full}. ``At NLA's quality'' interpolates
the baseline's coefficient sweep (Figure~\ref{fig:quality-matched}) to
NLA's quality level instead, so every column in a model block is evaluated
at approximately the same quality cost.}
\label{tab:quality-matched-summary}
\begin{tabular}{llrrr}
\toprule
Model & Method & Word \% & Quality \% & Word \% at NLA quality \\
\midrule
Qwen2.5-7B & DiffMean & 17.4 & 95.1 & 16.5 \\
Qwen2.5-7B & CAA (fixed) & 15.2 & 96.0 & 20.5 \\
Qwen2.5-7B & NLA steering & 44.2 & 81.2 & N/A \\
\addlinespace
Gemma 3 12B & DiffMean & 10.3 & 60.7 & 9.7 \\
Gemma 3 12B & CAA (fixed) & 10.7 & 24.1 & 9.4 \\
Gemma 3 12B & NLA steering & 28.1 & 79.5 & N/A \\
\bottomrule
\end{tabular}
\end{table}

\begin{figure}[!ht]
\centering
\includegraphics[width=\linewidth]{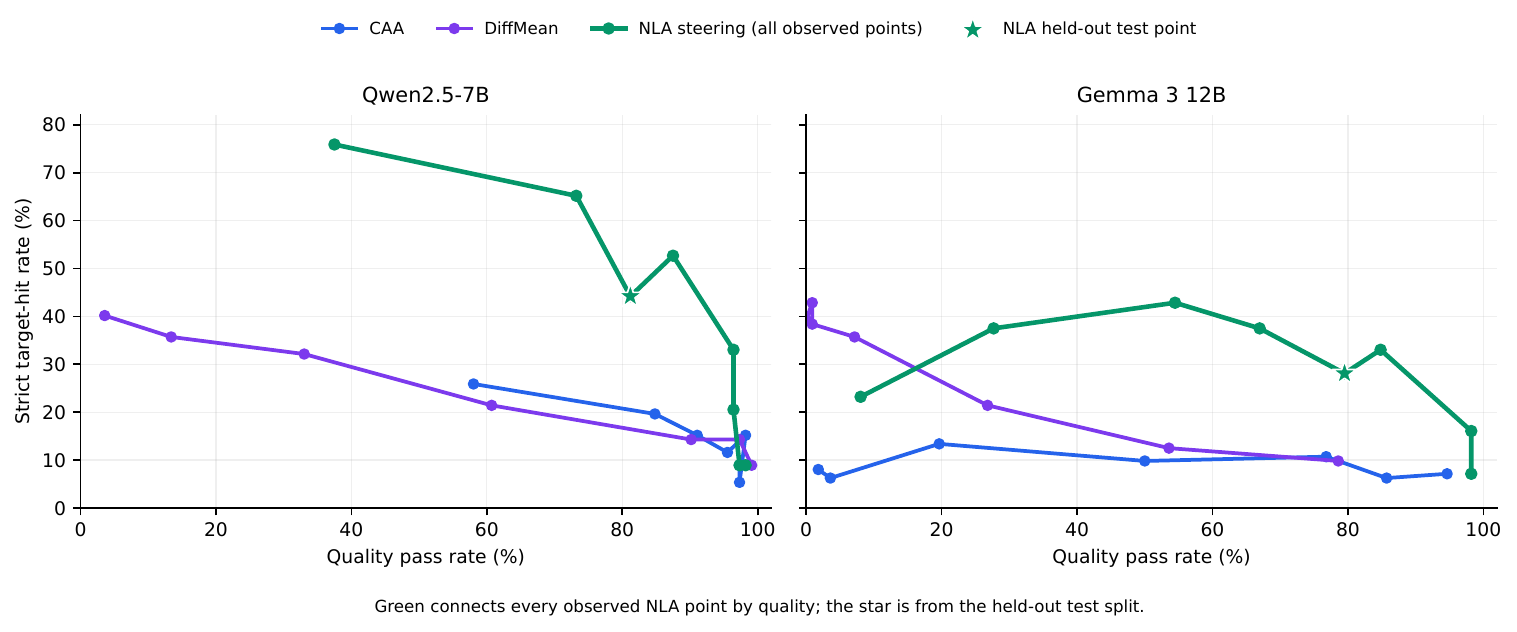}
\caption{Every observed NLA steering setting on the calibration split
(14 concepts, $n=112$/point at each coefficient), connected by quality,
alongside the same CAA and DiffMean sweeps. NLA is above both baselines at
nearly every shared quality level on Qwen and across most of the range on Gemma.
The star is the held-out setting from Table~\ref{tab:panel-full}. It uses a
different prompt split and a coefficient tuned for each concept, so it is
close to but not exactly on this calibration curve.}
\label{fig:quality-matched}
\end{figure}

\begin{figure}[!ht]
\centering
\includegraphics[width=\linewidth]{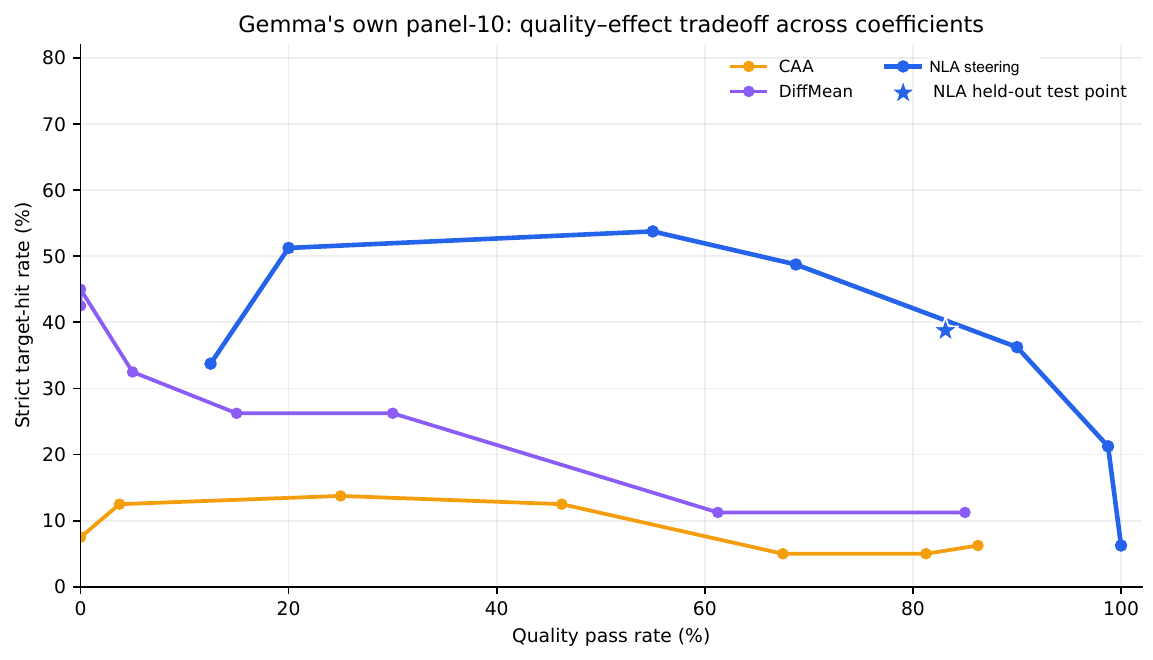}
\caption{Concept-word use and output quality across steering strengths on the 10 Gemma-selected
concepts. NLA exceeds CAA and DiffMean across most shared quality levels.
The star is the held-out setting from Table~\ref{tab:gemma-independent};
it uses a separate prompt split and per-concept tuning.}
\label{fig:gemma-panel10-quality-matched}
\end{figure}

NLA itself was swept on the same calibration split under an identical
procedure and concept set, so the comparison is not one point against two
curves. Figure~\ref{fig:quality-matched} overlays all three. NLA's curve
is above both baselines at nearly every shared quality level on Qwen and
across most of the range on Gemma. On Gemma, quality falls below about 20\%
beyond $\alpha=0.4$, and DiffMean is then higher. The starred point is the
held-out setting from Table~\ref{tab:panel-full}. It uses a separate prompt
split and a coefficient tuned for each concept. The point is close to the NLA
curve but does not lie exactly on it because the curve uses one shared
coefficient. This figure checks the coefficient-selection procedure and does
not replace Table~\ref{tab:panel-full}.
Figure~\ref{fig:gemma-panel10-quality-matched} repeats the comparison on
Gemma's own 10 selected concepts.

\section{Direction and injection diagnostics}
\label{sec:diagnostics}

The confirmation run produced 14 prompt-specific directions. Cosine similarity
to each concept average ranges from 0.716--0.807, while several
different-concept averages are even closer: 0.866 (concepts 287/90),
0.834 (354/171), and 0.813 (11/186). This geometry is consistent with the
related-vocabulary example in Section~\ref{sec:what-discovered} and suggests
broad, overlapping directions.

Wording also matters. On Gemma at $\alpha=0.2$, lexical and behavioral
casino reframings place a target word in 85\% and 55\% of responses,
respectively. An abstract reframing reaches 0\% despite high directional cosine
similarity.

Injection position matters as well. Table~\ref{tab:position} reports a
per-position sweep on one held-out braising prompt per model with 20 samples
per cell. User-side injection has no detectable effect, whereas injection
during generation strongly affects both models. A single intervention at the
final prompt token performs nearly as well as steering every generated token.
When we distribute the same total intervention magnitude across decoding, we
measure no effect. In this test, the magnitude added at each token matters more
than the total magnitude added across all tokens.

\begin{table}[!t]
\centering\small
\caption{Strict hit rate by injection position on one held-out prompt per
model ($n=20$ per cell). Qwen uses $\alpha=0.75$ and Gemma $\alpha=0.2$.
Three seeded random controls score 0\% in every cell and are omitted.}
\label{tab:position}
\begin{tabular}{llrr}
\toprule
Injection scheme & Position & Qwen & Gemma \\
\midrule
None & unsteered & 0.0 & 0.0 \\
\midrule
Constant per token & user begin & 0.0 & 0.0 \\
Constant per token & user response & 0.0 & 0.0 \\
Constant per token & user end & 0.0 & 0.0 \\
Constant per token & assistant begin & 0.0 & 0.0 \\
Constant per token & assistant response & \textbf{65.0} & \textbf{95.0} \\
\midrule
Fixed final prompt token & last prompt token & 60.0 & 95.0 \\
\midrule
Equal total energy & assistant response & 0.0 & 0.0 \\
\bottomrule
\end{tabular}
\end{table}
These are local diagnostics on a single concept and prompt, not general
chat-template rules.
\begin{table}[t]
\centering\small
\caption{Independent within-model sets. Percentage of responses containing one of the concept's words, with 95\% concept-bootstrap intervals (20,000 resamples). The sets differ, so columns are descriptive, not paired.}
\label{tab:gemma-independent}
\begin{tabular}{lrr}\toprule
Method & Qwen-selected 14 & Gemma-selected 10 \\\midrule
Unsteered & 5.8 [2.7, 9.4] & 5.0 [0.6, 10.0] \\
Fixed CAA & 15.2 [7.6, 23.2] & 9.4 [1.9, 18.1] \\
Calibrated CAA & 11.6 [4.5, 20.5] & 6.9 [1.2, 14.4] \\
DiffMean & 17.4 [8.9, 26.3] & 11.9 [1.2, 30.6] \\
NLA steering & \textbf{44.2} [32.6, 55.4] & \textbf{38.8} [28.7, 48.8] \\
SAE & 7.1 [3.1, 12.1] & 3.1 [0.0, 6.9] \\
LoReFT & 18.8 [11.6, 26.3] & 10.0 [3.8, 16.9] \\
Direct prompting & 80.8 [66.1, 91.1] & 93.8 [88.1, 98.8] \\\bottomrule
\end{tabular}
\end{table}

\section{Selected-panel judge results}
\label{sec:panel14-council}

Table~\ref{tab:panel14-gpt4omini} reports the completed \texttt{gpt-4o-mini-2024-07-18} run
over all eight method arms on both models: 10{,}752 judge calls, 10{,}751
parsed and one component rating assigned zero under the rule fixed before judging
for missing ratings. Every judge call returned the dated model. Random
directions use the seed-matched controls from the panel design.

\begin{table*}[t]
\centering
\scriptsize
\setlength{\tabcolsep}{4.2pt}
\caption{Selected-panel AxBench judge results ($n=224$ responses per row).
H is the strict harmonic mean. C, I, and F are concept relevance,
instruction relevance, and fluency.}
\label{tab:panel14-gpt4omini}
\begin{tabular}{llrrrr}
\toprule
Model & Method & H & C & I & F \\
\midrule
Qwen2.5-7B & Unsteered & .131 & .112 & 1.960 & 1.366 \\
 & Random 17 & .110 & .103 & 1.906 & 1.174 \\
 & Random 42 & .108 & .094 & 1.915 & 1.201 \\
 & Random 101 & .133 & .120 & 1.902 & 1.174 \\
 & Fixed CAA & .104 & .094 & 1.866 & 1.054 \\
 & Calibrated CAA & .132 & .116 & 1.897 & 1.237 \\
 & DiffMean & .212 & .188 & 1.906 & 1.277 \\
 & NLA steering & \textbf{.416} & .402 & 1.821 & 1.116 \\
\midrule
Gemma 3 12B & Unsteered & .140 & .120 & 1.978 & 1.299 \\
 & Random 17 & .000 & .005 & .000 & .000 \\
 & Random 42 & .000 & .005 & .005 & .000 \\
 & Random 101 & .000 & .005 & .000 & .000 \\
 & Fixed CAA & .015 & .040 & 1.156 & .299 \\
 & Calibrated CAA & .070 & .080 & 1.902 & .978 \\
 & DiffMean & .130 & .192 & 1.388 & .746 \\
 & NLA steering & \textbf{.250} & .255 & 1.746 & 1.054 \\
\bottomrule
\end{tabular}
\end{table*}

{
\section{Human scoring of the judge rubric}
\label{sec:human-rubric}

{We scored all 112 prepared records on the binary usable label, 56
each. One half covers all 14 concepts and includes all 13 records where Opus~5
and GPT-5.6 disagree, plus 43 records where they agree. The other half
contains 56 agreement records. Over all 112 records, human agreement is 85.7\%
with Opus~5 ($\kappa=0.71$) and 84.8\% with GPT-5.6 ($\kappa=0.69$). On the half
with the disagreements, agreement is 87.5\% with Opus~5 and 85.7\% with GPT-5.6;
on the other half, it is 83.9\% with both. On the 13 disagreements, the human
label agrees with Opus~5 seven times and GPT-5.6 six times. On the 99 records
where the judges agree, the human label matches them on 89.}

The comparison concerns the judges' binary usable labels, not the automated checks
for length, repetition, and similarity to the unsteered answer. GPT-5.6
reproduces the primary \texttt{gpt-4o-mini-2024-07-18} judge's central
selected-panel ordering: NLA ranks above DiffMean and both CAA variants on
both models. The human agreement with GPT-5.6 therefore provides an indirect
check on that ordering. It does not compare the two judges' numerical AxBench
scores directly.
}

\section{Concepts chosen in advance details}
\label{sec:outcome-blind-panel-appendix}

The ten concepts in Section~\ref{sec:outcome-blind-panel} were frozen before
new model outputs were generated. Selection used concept labels and prompt
text. All historical steering scores were excluded from the selection process.
The panel contains five lexical or domain concepts and five abstract or
stylistic concepts. This is a curated panel, so its results describe these ten
concepts. Estimating performance across all of Concept500 requires a larger
study.

\begin{table}[t]
\centering
\small
\caption{Evaluation setup fixed before testing the concepts chosen in advance. Counts are per
model.}
\label{tab:axb44-protocol}
\begin{tabular}{lp{8.1cm}}
\toprule
Element & Setup \\
\midrule
Concept panel & 10 concepts, with 5 lexical or domain concepts and 5 abstract or stylistic concepts \\
Prompt material & 40 concept-specific Concept500-negative prompts and 4 shared AlpacaEval prompts \\
Calibration & 4 prompt assignments per concept, 1 sample per assignment, and a model-specific coefficient grid \\
Held-out evaluation & 4 disjoint prompt assignments per concept and 2 paired generation seeds, giving 80 cells per named arm \\
Methods & Unsteered, AxBench PromptSteering, DiffMean, calibrated CAA, prompt-specific NLA, and 3 matched random directions \\
Primary metric & AxBench harmonic score combining concept relevance, instruction relevance, and fluency \\
Sensitivity metric & Whole-word incidence from a fixed label-token rule; response text only \\
Judge & Three verbatim AxBench LM-judge templates per response; \texttt{gpt-4o-mini-2024-07-18}; temperature 0; strict harmonic mean \\
Inference & Multilevel bootstrap over concepts and prompts, with Holm correction \citep{holm1979simple} for the two NLA comparisons within each model \\
\bottomrule
\end{tabular}
\end{table}

For NLA, each prompt receives its own direction. The activation is verbalized,
the concept sentence is appended to the verbalized description, and the
edited and original descriptions are reconstructed. Their difference is the
steering direction. DiffMean and calibrated CAA use one fixed direction per concept. Every direction is unit-normalized and scaled by
$\alpha\lVert h_t\rVert_2$ during generation.

\textbf{Judging.} We scored each complete archived response with three
separate temperature-zero calls to \texttt{gpt-4o-mini-2024-07-18}, using
AxBench's released concept-relevance, instruction-relevance, and fluency
templates verbatim from repository commit \texttt{41c8332}. Each component
is rated from 0 to 2. The primary score is their strict harmonic mean, which
is zero when any component is zero. The judge received the full response up
to the study's 96-token generation limit, with no additional extraction or
truncation. Raw prompts, completions, ratings, parse status, returned model,
usage, retry count, and hashes were retained. This reproduces the AxBench
judge rubric through a local adapter that can resume interrupted runs. The
adapter and verbatim template copies are stored under
\texttt{lab/experiments/axbench\_lexicality20/} in the working
repository.
{
\begin{table}[t]
\centering
\small
\caption{Paired comparisons planned before running. Positive differences favor NLA.
Confidence intervals use 10,000 multilevel-bootstrap repetitions.}
\label{tab:axb44-primary}
\begin{tabular}{llrrr}
\toprule
Model & Comparison & Difference & 95\% CI & Holm $p$ \\
\midrule
Qwen2.5-7B & NLA minus DiffMean & $-0.183$ & $[-0.514,0.130]$ & .2614 \\
Qwen2.5-7B & NLA minus calibrated CAA & $+0.275$ & $[0.034,0.508]$ & .0504 \\
Gemma 3 12B & NLA minus DiffMean & $-0.158$ & $[-0.348,0.025]$ & .1808 \\
Gemma 3 12B & NLA minus calibrated CAA & $+0.085$ & $[-0.063,0.225]$ & .2472 \\
\bottomrule
\end{tabular}
\end{table}

\FloatBarrier
\textbf{Concept-word comparison and retuning.}
The poster reports the concept-word NLA-minus-DiffMean gaps alongside the
judge comparison. The original strengths were selected using $H$. In a
post-hoc sensitivity analysis, we instead selected each method's strength by
its concept-word percentage on the saved calibration prompts and evaluated
the same held-out prompts and random seeds. Table~\ref{tab:axb44-word-gaps}
reports both comparisons. Positive values favor NLA.

\begin{center}
\refstepcounter{table}\label{tab:axb44-word-gaps}
\small
\textbf{Table \thetable:} NLA-minus-DiffMean differences in concept-word
percentage on the 10 concepts chosen before steering. Intervals are 95\%
concept-bootstrap intervals. Word-tuned results are post-hoc.\par\smallskip
\begin{tabular}{lrr}
\toprule
Model & $H$-tuned gap & Word-tuned gap \\
\midrule
Qwen2.5-7B & $-3.8$ [$-31.3$, $20.0$] & $+3.8$ [$-27.5$, $31.3$] \\
Gemma 3 12B & $-18.8$ [$-47.5$, $8.8$] & $-15.0$ [$-48.8$, $18.8$] \\
\bottomrule
\end{tabular}
\end{center}

The point ordering changes on Qwen after retuning but not on Gemma, and every
interval allows either method to lead. Each setting uses only four calibration
responses. In 15 of 60 method--concept settings, none of the tested strengths
produces a concept word, so the rule chooses the smallest strength. This check
does not replace the planned comparison based on $H$.

\section{Random set of 50 concepts}
\label{sec:random50-panel}
\label{sec:v2}
\label{sec:v2-condensed}

We drew 50 concepts with seed 20261012 from the 435 Concept500 concepts that
were not among 65 concepts used in earlier reported concept sets. We copied the word
lists, tuning rule, prompt split, and generation settings from the selected
panel protocol. Each method produced 800 held-out responses per model.
Table~\ref{tab:random50-panel} reports the concept-word and automated quality
results.

\begin{table*}[ht]
\centering

\caption{Results on the random set of 50 concepts. The concept-word percentage is the
percentage of responses containing a concept word, with 95\% intervals from
20,000 concept-level resamples. Quality is the automated pass rate.}
\label{tab:random50-panel}
\small
\begin{tabular}{lcccc}
\toprule
& \multicolumn{2}{c}{Qwen2.5-7B} & \multicolumn{2}{c}{Gemma-3-12B} \\
\cmidrule(lr){2-3}\cmidrule(lr){4-5}
Method & Concept words \% & Quality \% & Concept words \% & Quality \% \\
\midrule
Unsteered       & 7.4 [4.8, 10.1]   & 96.9 & 4.5 [2.6, 6.6]   & 98.0 \\
Fixed CAA       & 9.0 [5.3, 13.4]   & 93.8 & 7.0 [3.5, 11.4]  & 32.8 \\
Calibrated CAA  & 9.5 [5.5, 14.1]   & 94.6 & 4.6 [3.0, 6.4]   & 90.5 \\
DiffMean        & 12.8 [8.3, 17.8]  & 94.6 & 10.3 [6.1, 15.4] & 68.4 \\
NLA steering    & 25.1 [18.5, 32.0] & 83.0 & 19.0 [13.9, 24.4]& 83.9 \\
Direct prompting& 78.0 [71.1, 84.3] & 78.1 & 83.9 [77.9, 89.3]& 87.0 \\
\bottomrule
\end{tabular}
\end{table*}

The paired NLA-minus-DiffMean difference is $+12.4$ percentage points on Qwen
(95\% CI $[6.1,18.9]$) and $+8.8$ points on Gemma
(95\% CI $[2.1,15.0]$). NLA also has a lower automated quality-pass rate than
DiffMean on Qwen, but a higher rate on Gemma. These results concern concept-word use on one fixed random sample. We did not run a new LLM-judge evaluation
on this set. The pool excluded concepts in earlier reported concept sets, but not
every concept that had appeared in an earlier screen.

\section{Comparison on concepts selected by each method}
\label{sec:matched-tuning-comparison}

In this Qwen-only experiment, we sampled 100 concepts from the 240 eligible
Concept500 concepts after excluding all previously selected, shortlisted,
confirmed, or reported concepts. Each method selected its top 20 concepts.
The two sets share eight concepts. We held word lists, tuning objective, prompt
budget, model revision, strengths, and generation settings fixed, then scored
both methods on both sets. Table~\ref{tab:q2-cross} shows the primary results.

\begin{table}[ht]
\centering

\caption{Responses with concept words (\%) when each method is scored on each
method's selected concepts with matched tuning (Qwen2.5-7B). CI: 95\%
concept-cluster bootstrap.}
\label{tab:q2-cross}
\small
\begin{tabular}{lcc}
\toprule
 & NLA concepts & DiffMean concepts \\
\midrule
NLA steering       & 29.7 [22.5, 37.2] & 42.5 [31.3, 53.8] \\
DiffMean           & 17.2 \phantom{0}[8.4, 27.5] & 18.4 [10.3, 27.2] \\
\midrule
DiffMean $-$ NLA   & $-12.5$ [$-23.1$, $-0.3$] & $-24.1$ [$-38.1$, $-9.4$] \\
\midrule
Prompting          & 91.9 [85.9, 97.2] & 91.6 [85.3, 97.2] \\
Unsteered          & \phantom{0}6.9 \phantom{0}[4.1, 10.0] & \phantom{0}6.6 \phantom{0}[3.4, 10.3] \\
\bottomrule
\end{tabular}
\end{table}

The difference between the two DiffMean-minus-NLA gaps is $-11.6$ points
(95\% CI $[-28.4, +5.3]$). NLA scores higher on both concept sets, and its
lead is larger on DiffMean's concepts. This is opposite to the claim that each
method should gain on concepts selected by its own search. The interval includes
zero, so the data do not show a clear difference between the two sets. Removing
one concept at a time gives differences from $-16.1$ to $-6.6$ points.

\section{DiffMean mirror selection runs}
\label{sec:diffmean-mirror}

{These runs test how closely a DiffMean selection procedure can mirror the
original NLA selection procedure. The approximate mirror had
the flow 65 archived candidates $\rightarrow$ 30 ranked for confirmation
$\rightarrow$ 6 confirmed. On held-out prompts, DiffMean reached 46.9\%
concept-word percentage and NLA reached 36.5\%, a difference of 10.4 points
(95\% CI $[-3.1,24.0]$). This run omitted the early discovery-confidence
filter and used the strongest of three confirmation controls. The stricter
mirror restored that filter and the seed-42 control, giving
$65 \rightarrow 4 \rightarrow 0$. No concept reached calibration or held-out
evaluation, and no threshold was changed after confirmation. The approximate
run therefore gives a descriptive six-concept comparison; the stricter run
does not give an end-to-end comparison under the original selection rule.}

\section{Changing the source of the explanation}
\label{sec:explanation-source-ablation}

We rebuilt the NLA directions for the 14 selected concepts using three
explanation sources and
scored them on held-out prompts with matched strengths and generation settings.
Table~\ref{tab:q3-ablation} shows the results, and
Table~\ref{tab:q3-differences} gives the paired differences between conditions.

\begin{table}[ht]
\centering

\caption{Concept-word percentage (\%) by explanation source (Qwen2.5-7B,
14 selected concepts, 224 responses per condition). A uses each prompt's own
verbalization, B uses another prompt's verbalization (cyclic), C uses a fixed
calibration prompt's verbalization for all. CI: 95\% concept-cluster
bootstrap.}
\label{tab:q3-ablation}
\small
\begin{tabular}{lccc}
\toprule
Condition & Concept words \% & Coverage \% & Quality pass \% \\
\midrule
A: current prompt  & 48.7 [36.2, 60.7] & 57.1 [43.8, 70.5] & 85.7 [73.7, 94.6] \\
B: other prompt    & 27.7 [19.6, 36.2] & 36.6 [27.7, 45.5] & 92.9 [88.0, 96.9] \\
C: fixed prompt    & 31.3 [21.4, 42.0] & 42.9 [31.3, 53.6] & 95.5 [92.0, 98.7] \\
\bottomrule
\end{tabular}
\end{table}

\begin{table}[ht]
\centering

\caption{Paired differences in concept-word percentage (pp) between
explanation-source conditions. CI: 95\% concept-cluster bootstrap.}
\label{tab:q3-differences}
\small
\begin{tabular}{lcc}
\toprule
Comparison & Change (pp) & 95\% CI \\
\midrule
A $-$ B (current $-$ other)  & $+21.0$ & [$+13.0$, $+28.6$] \\
A $-$ C (current $-$ fixed)  & $+17.4$ & [$+7.6$, $+27.7$] \\
B $-$ C (other $-$ fixed)    & $-3.6$  & [$-15.2$, $+6.3$] \\
\bottomrule
\end{tabular}
\end{table}

The current prompt's verbalization produces higher concept-word percentage than
both alternatives. Both alternative sources still produce hits above the
unsteered and random baselines, so a current-prompt explanation is not required
to increase concept-word use but adds to the effect. Condition A has a lower quality
pass rate, consistent with stronger steering trading off against output
quality.
}

\end{document}